\documentclass[conference]{IEEEtran} 

\usepackage{cite}
\usepackage{amsmath,amssymb,amsfonts}
\usepackage{algorithmic}
\usepackage{graphicx}
\usepackage{textcomp}
\usepackage{xcolor}
\def\BibTeX{{\rm B\kern-.05em{\sc i\kern-.025em b}\kern-.08em
    T\kern-.1667em\lower.7ex\hbox{E}\kern-.125emX}}

\usepackage{comment} 

\usepackage{hyperref} 
\usepackage{booktabs} 
\usepackage[dvipsnames]{xcolor} 
\usepackage{subcaption}    

\begin{document}
\title{Discourse-Level Watermarking using Rhetorical Structure Theory}

\author{
\IEEEauthorblockN{Charlie McMichael}
\IEEEauthorblockA{\textit{Department of Computer} \\ \textit{ and Information Sciences,} \\
\textit{University of Strathclyde}\\
Glasgow, United Kingdom \\
charlie.mcmichael@strath.ac.uk}
\and
\IEEEauthorblockN{Dmitri Roussinov}
\IEEEauthorblockA{\textit{Department of Computer} \\ \textit{ and Information Sciences,} \\
\textit{University of Strathclyde}\\
Glasgow, United Kingdom \\
dmitri.roussinov@strath.ac.uk}
\and
\IEEEauthorblockN{Serge Sharoff}
\IEEEauthorblockA{\textit{School of Languages,}\\ \textit{Cultures and Societies,} \\
\textit{University of Leeds}\\
Leeds, United Kingdom \\
S.Sharoff@leeds.ac.uk}
}

\maketitle

\begin{abstract}


Large language model (LLM) generated text is increasingly difficult to distinguish from human writing. However, many existing text watermarking schemes remain vulnerable to paraphrasing and other meaning-preserving transformations. To address this limitation, we propose, to the best of our knowledge, the first discourse-level watermarking framework grounded in Rhetorical Structure Theory (RST). Rather than relying on lexical choices, our approach exploits rhetorical relations and their hierarchical organisation as a carrier of watermarking signals.

We realise the approach as a prompt-based, black-box pipeline that requires no access to model internals and can be applied to off-the-shelf LLMs. We evaluate its effectiveness and robustness across multiple datasets and text generation settings. Experimental results demonstrate competitive detection performance prior to paraphrasing, with true positive rates of 97--99\% at a false positive rate of 1\%. Compared with PostMark, a strong black-box watermarking baseline, our approach improves robustness to paraphrasing by approximately 15 percentage points overall and 18 percentage points on the OpenGen dataset, without materially degrading output quality.

These findings identify discourse structure as a promising and largely unexplored dimension of text watermarking, opening new opportunities for reliable provenance verification of LLM-generated content in settings where rewriting is expected.

\end{abstract}


\section{Introduction}
\label{sec:introduction}

Large language models (LLMs) now generate coherent, contextually rich, and stylistically adaptive text across domains including journalism, education, and scientific communication \cite{brown2020language,achiam2023gpt,touvron2023llama}. As these systems increasingly emulate human linguistic and rhetorical behaviour, the distinction between human-authored and machine-generated text becomes progressively harder to establish \cite{kirchenbauer2023watermark,shumailov2023curse,zhang2024remark}. This shift has practical and societal consequences. LLM outputs can accelerate misinformation, complicate academic integrity and authorship verification, and introduce risks when future models are trained on synthetic text \cite{shumailov2023curse}. Addressing these risks requires technical mechanisms that support verifiable provenance while preserving meaning and quality \cite{rastogi2024revisiting,feng2024certified}.

Watermarking is a prominent approach to provenance auditing for LLM text. Statistical or lexical watermarking methods embed a hidden signal by biasing token choices, enabling post hoc detection while aiming to preserve fluency \cite{kirchenbauer2023watermark,liu2024survey,kuditipudi2023robust,Aaronson,liu2023semantic}. However, robustness remains a core limitation. Paraphrasing, back-translation, and adversarial rewriting can disrupt token-level regularities while keeping semantics largely intact, thereby reducing watermark detectability \cite{rastogi2024revisiting,liu2024survey,zhang2024remark}. Recent results have sharpened this concern by showing that strong robustness can be difficult to guarantee under realistic editing operations \cite{zhang2024remark}. These challenges motivate exploring watermark carriers beyond surface form.

In this paper, we propose a discourse-level watermarking method grounded in Rhetorical Structure Theory (RST) \cite{mann1988rhetorical}. Rather than encoding a signal in token distributions, we encode it through constraints on rhetorical relations between discourse units. The underlying premise is that high-quality paraphrases tend to preserve a text's communicative intent and discourse organisation even when they substantially alter wording. This shift in carrier is central to the \textbf{originality} of our approach: it leverages discourse structure as a stable channel for attribution under meaning-preserving transformation.

We implement the method as a prompt-based, black-box pipeline that requires no access to model internals and can be applied to off-the-shelf LLMs, enabling practical deployment across model providers. We evaluate detectability using the standard in the prior work metrics: true positive rate (TPR) at a fixed false positive rate (FPR) of 1\%. We also quantify the impact of paraphrasing on detection performance. Experiments use GPT-4.1 to generate and score watermarks on three datasets adopted from prior work \cite{chang2024postmarkrobustblackboxwatermark}: OpenGen, LFQA, and FactScore.

Our results indicate that discourse-level watermarking achieves competitive detectability at 1\% FPR while improving robustness to paraphrasing relative to a strong prompt-based baseline. In particular, we observe similar pre-attack detection rates and consistently higher post-paraphrase detectability on challenging settings, notably OpenGen, supporting the \textbf{significance} of discourse-level carriers in scenarios where rewriting is expected.

In summary, we make three contributions: 
\begin{itemize}
\item We introduce a discourse-level, RST-based watermarking framework that embeds and verifies provenance signals through rhetorical relations rather than token distributions.
\item We present a practical prompt-based implementation that operates in a black-box setting and is compatible with off-the-shelf LLMs.
\item We provide quantitative evaluation and ablation evidence showing competitive detectability and improved robustness to paraphrasing relative to a strong prompt-based baseline.
\end{itemize}

\section{Related Work}

\subsection{Watermarking}

A good watermark should balance multiple qualities that ensure it is effective, resilient, and unobtrusive \cite{zhang2024remark,dathathri2024scalable,Aaronson,piet2023mark,rastogi2024revisiting,feng2024certified,giboulot2024watermax,ghosal2023towards,zhang2024watermarks,hou2023semstamp,liu2023semantic}. While these properties are well established in classical digital watermarking, they take on new significance for text generated by large language models (LLMs), where linguistic and semantic constraints limit the available embedding space:

\textbf{Effectiveness} refers to the ability of a watermark to be reliably detected by authorized systems using its designated verification method. It must consistently identify marked text across topics, styles, and text lengths without false positives or negatives.

\textbf{Robustness} measures the watermark’s capacity to withstand intentional or unintentional alterations such as paraphrasing, summarization, translation, or adversarial rewording. A robust watermark remains detectable when the text’s surface form changes but its semantic structure is preserved.

\textbf{Fidelity} ensures that watermark embedding does not degrade the text’s readability or meaning. High-fidelity watermarks maintain grammatical correctness, natural style, and semantic equivalence between the watermarked and non-watermarked text.

\textbf{Efficiency} concerns the computational cost of both embedding and detection. Practical watermarking approaches should be lightweight, scalable, and suitable for integration with real-time generation workflows.

\textbf{Undetectability} describes the watermark’s invisibility to unauthorized users and models. A watermark should not be perceptible by human readers or detectable without access to the secret key or detection protocol, ensuring that verification remains a secure and controlled process \cite{zhang2024remark, petitcolas2000watermarking}.


\subsection{Paraphrasing Impact on Watermarking}

Paraphrasing is the act of altering a piece of text in a way that retains the original meaning. This is achieved via changing the words and sentences with those of similar meaning, such as changing the word "car" to the word "vehicle". Paraphrasing attacks are when someone tried to alter the text in some way to remove an embedded watermark, and are difficult to defend against. Many current systems use adversarial training to better defend their model against these types of attacks by training them on embedded text that has undergone paraphrasing \cite{lei2018discrete}.

\subsection{The Approaches to Text Watermarking}

Watermarking text generated by LLM has its many challenges: 
we can’t know how long a generated text structure will be, we don’t know what topic it may be on, and we don’t know what prior information the user might have provided to the LLM. 
Compared to watermarking images there is much less usable space (redundancy) to work with, so Cryptography is not a viable option. Instead, there are three main forms of LLM watermarking: 1) rule-based 2) statistical and 3) prompt-based \cite{zhang2024remark}. 

\textbf{Rule-based} watermarking focuses on altering the text at the word or sentence level. It replaces the words in the sentence with their synonyms from a dictionary. Although it can also alter the syntactic structures of sentences, this approach is obviously vulnerable to paraphrasing and similar rule-based text altering attacks \cite{zhang2024remark}. 

\textbf{Statistical} (AKA "lexical" or "probabilistic")  watermarking represents one of the earliest and most practical approaches to identifying AI-generated text. These methods, exemplified by the work of \cite {kirchenbauer2023watermark} and subsequent refinements \cite{liu2024survey,kuditipudi2023robust, Aaronson, liu2023semantic}, embed imperceptible statistical signals into the token distribution during generation. By biasing word selection, lexical watermarking enables reliable post hoc detection of generated text while preserving fluency and coherence. Although effective against naive attacks such as random token substitutions, lexical reordering, and simple synonym-based paraphrasing, these techniques face significant challenges when subjected to more sophisticated perturbations including neural paraphrasing, back-translation, or adversarial rewording \cite{rastogi2024revisiting, liu2024survey, zhang2024remark} 

\textbf{Prompt-based watermarking}: recent work has proposed a complementary class of prompt-based watermarking approaches \cite{chang2024postmarkrobustblackboxwatermark,dasgupta2024watermarking}, in which watermark patterns are embedded through instructional prompts rather than direct manipulation of the model’s token probabilities. These methods operate entirely in a black-box setting and rely on the model’s own linguistic regularities to carry the watermark signal, enabling watermarking without model access or retraining.

In our study, we adopt a prompt-based watermarking strategy because it enables direct control over the generation process at the discourse level. By structuring prompts to guide rhetorical and relational coherence, the model can embed watermark cues that align with the text’s semantic organization rather than its surface form. This approach provides several advantages: it enhances robustness to paraphrasing and reformatting, since the watermark is tied to discourse relations rather than token sequences; it maintains textual fluency and naturalness, as the model operates within its normal generation dynamics; and it allows for \textit{interpretable} watermark patterns, where specific discourse structures can serve as verifiable markers of provenance. For these reasons, we evaluate our discourse-level prompt-based method against other existing prompt-based approaches to assess its relative resilience and interpretability. 

\subsection{Rhetorical Structure Theory}  

Rhetorical Structure Theory (RST) characterises a text in terms of the functional relations that hold between spans of discourse \cite{mann1988rhetorical}. Table~\ref{tab:rst_examples} provides five concise examples of common relations. RST represents a document as linked discourse units, where each link specifies how one span supports, motivates, contrasts with, or otherwise relates to another, and thus captures structure beyond a flat sentence sequence.

A central distinction in RST is between the Nucleus (N) and the Satellite (S). The Nucleus conveys the main claim or action that can stand on its own, while the Satellite provides supporting material such as explanation, justification, or context. The Satellite is typically dependent on the Nucleus for its interpretation \cite{mann1988rhetorical}.

This discourse-level view is useful in our setting because meaning-preserving edits, such as paraphrase, can substantially change surface wording while retaining communicative intent and discourse organisation.

\begin{table*}[h]
\centering
\begin{tabular}{p{2.0 cm}p{3.0cm}p{5.0cm}}
Relation & Nucleus (N) & Satellite (S) \\
Explanation & The road is wet. & It rained overnight. \\
Evidence & The cake is done. & A toothpick comes out clean. \\
Contrast & The book is short. & Yet it covers every key plot point. \\
Background & She packed a jacket. & The forecast predicted cold weather. \\
Condition & The picnic will happen. & If the rain stops. \\
\end{tabular}
\caption{Examples of RST relations.}
\label{tab:rst_examples}
\end{table*}


\begin{figure*}[t]
    \centering
    \begin{subfigure}[b]{0.24\textwidth}
        \includegraphics[width=\textwidth]{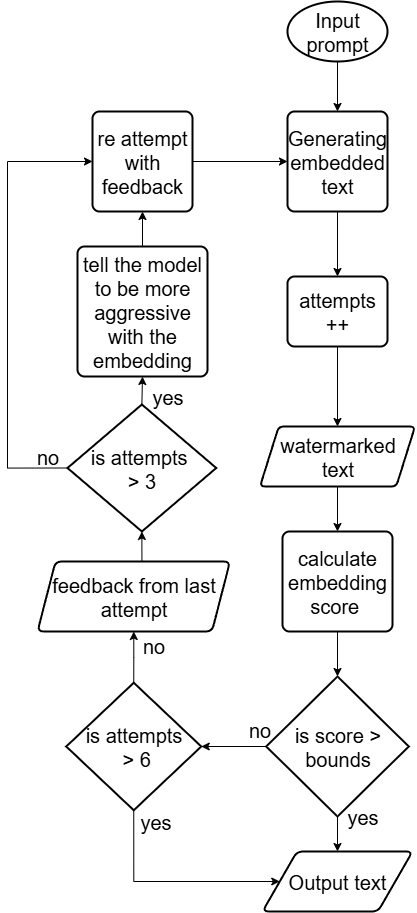}
        \caption{Watermark Embedding flow chart}
        \label{fig:embedding}
    \end{subfigure}
    \begin{subfigure}[b]{0.24\textwidth}
        \includegraphics[width=\textwidth]{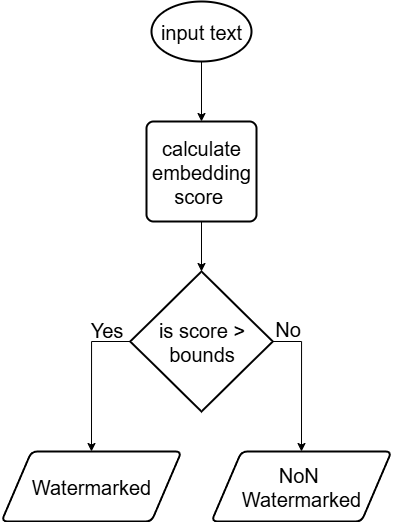}
        \caption{Extraction flow chart}
        \label{fig:extraction}
    \end{subfigure}
    \caption{Watermark detection and embedding flow charts}
    \label{fig:embeddingAndextractionFlow}
\end{figure*}

\section{Methodology}
\label{sec:methodology}

\begin{figure*} 
\includegraphics[width=\textwidth]{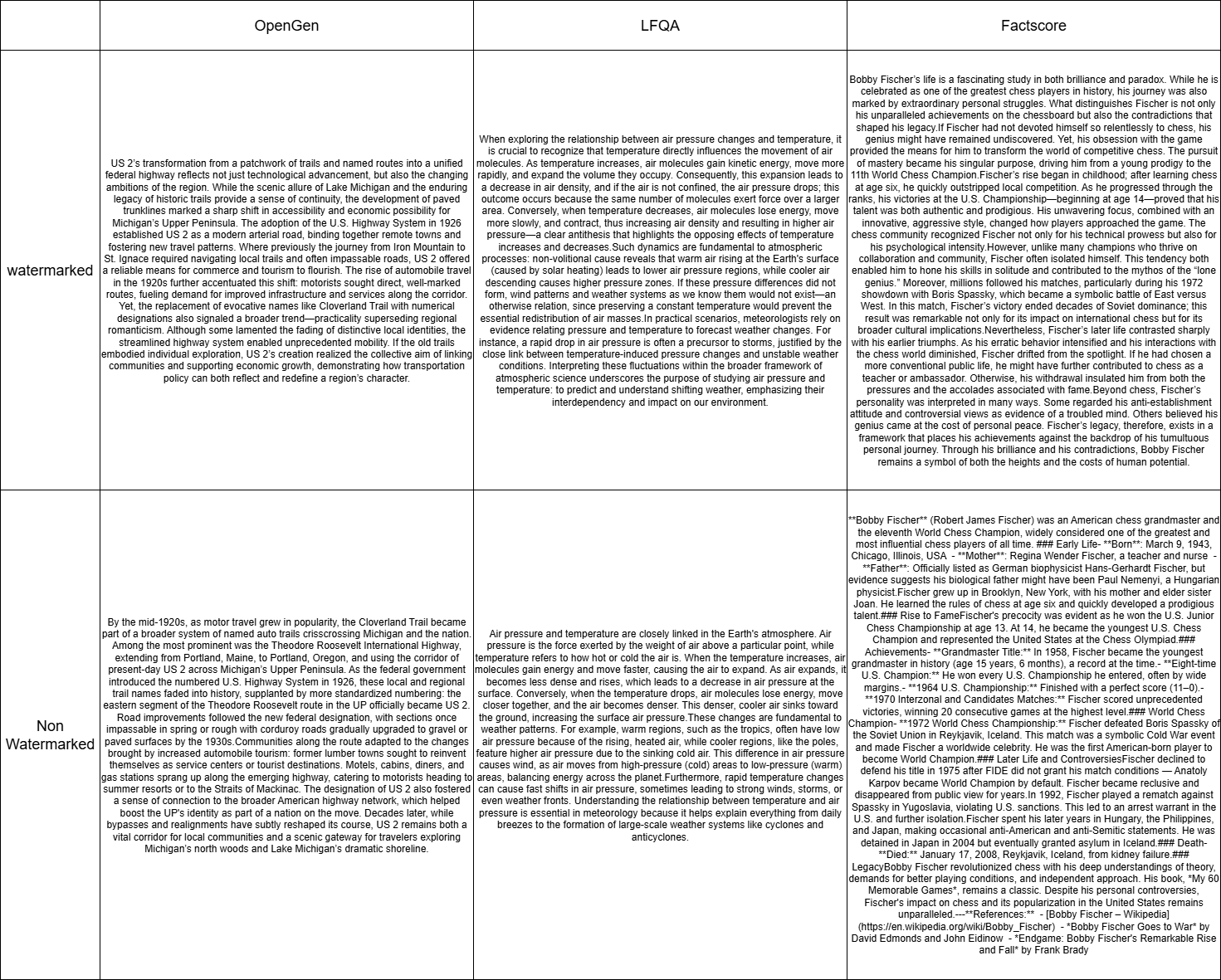}
    \caption{Pairs of watermarked and non-watermarked texts from all 3 datasets. }
    \label{fig:textcomp}
\end{figure*}

\begin{figure*} 
\includegraphics[width=\textwidth]{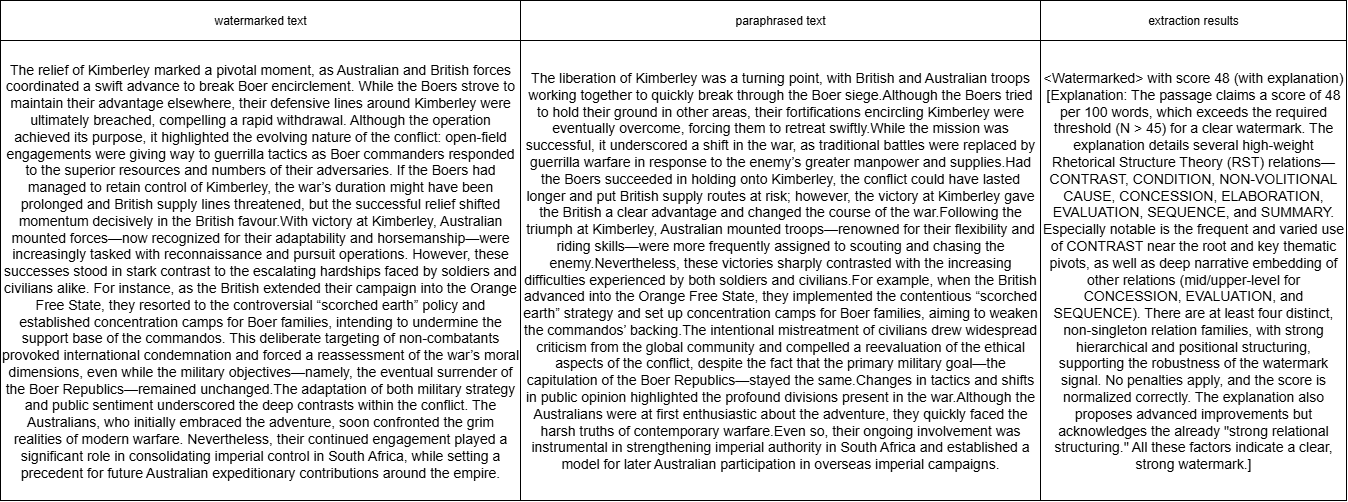}
    \caption{Example of watermarked text before and after paraphrasing along with the detection report.}
    \label{fig:Parcomp}
\end{figure*}  

We conduct experiments to test whether RST can support an effective, non-evasive watermark for AI-generated text. Our objective is a watermarking approach that (1) preserves the quality and meaning of the original text and (2) remains robust under paraphrasing. We use a prompt-based approach that embeds and detects rhetorical structure relations in text. 

A high-level overview of the workflow is shown in Figure~\ref{fig:embeddingAndextractionFlow}. To improve robustness, we use a revision loop with a maximum of $N=6$ attempts. At each attempt, a watermark is inserted and then detected (extracted) by comparing the reported score with a specified threshold. We use a prompt-based \emph{inserter} that asks a general-purpose LLM to generate or revise a passage whose discourse structure exhibits a controlled density of selected RST relations. The inserter prompt contains:

\begin{itemize} \item \textbf{Relation inventory:} a set of rhetorical relations with brief definitions and associated weights. \item \textbf{Structural rules:} the commands that insert several high-weight relations in nucleus/root positions, supported by lower-weight satellite relations in a clear hierarchy. \item \textbf{Target strength:} an instruction to meet a watermark-strength objective computed as a length-normalised relation-weight sum (per fixed word budget), reducing spurious inflation for longer passages. \end{itemize}

Key prompt parameters (for example, relation weights, the operational definition of \textit{high-value}, and the decision bounds used later for classification) were manually tuned after preliminary experimentation. Full prompt templates and parameter settings are documented in our GitHub repository\footnote{https://github.com/charlieMcM/Discourse-Level-Watermarking-using-Rhetorical-Set-Theory}. If an output is scored as insufficiently watermarked by the downstream scorer and decider, the inserter is re-applied with brief feedback (for example, increasing nucleus high-value relations or adjusting relation diversity) until the target strength is met or the attempt limit is reached. 

We used three datasets from prior watermarking work \cite{chang2024postmarkrobustblackboxwatermark}: (1) \textbf{OpenGen}, which asks the underlying LLM to generate continuations of given text (290 samples), (2) \textbf{LFQA}, which asks the LLM to answer a question (265 samples), and (3) \textbf{FactScore}, in which the LLM generates a biography (291 samples). All experiments use GPT-4.1 as the underlying LLM. 

As established in prior work (e.g., \cite{chang2024postmarkrobustblackboxwatermark,kirchenbauer2023watermark}), we report true positive rate (TPR) at a fixed false positive rate (FPR) of 1\%. We also report the impact of paraphrasing on TPR.

\section{Results}

\begin{table*}[t]
\centering
\caption{True Positive Rate (TPR) at 1\% FPR across datasets (\textcolor{BrickRed}{before paraphrasing} / \textcolor{PineGreen}{after paraphrasing}) using GPT-4.1}
\label{tab:tpr}
\begin{tabular}{lcc}
\toprule
\textbf{Dataset} & RST watermarking & PostMark @12 \\
\midrule
lfqa      & \textcolor{BrickRed}{96.6\%} / \textcolor{PineGreen}{66.8\%}& \textcolor{BrickRed}{99.4\%} / \textcolor{PineGreen}{65\%} \\
openGen   & \textcolor{BrickRed}{99.0\%} / \textcolor{PineGreen}{76.9\%}& \textcolor{BrickRed}{97.0\%} / \textcolor{PineGreen}{59.4\%} \\
factScore & \textcolor{BrickRed}{100\%} / \textcolor{PineGreen}{88.0\%}& - \\
combined  & \textcolor{BrickRed}{98.6\%} / \textcolor{PineGreen}{77.5\%}& \textcolor{BrickRed}{98.2\%} / \textcolor{PineGreen}{62.2\%} \\
\bottomrule
\end{tabular}
\end{table*}

\subsection{TPR Comparison with the Baselines}

\begin{figure*}[t] 
    \centering
    \includegraphics[width=\textwidth]{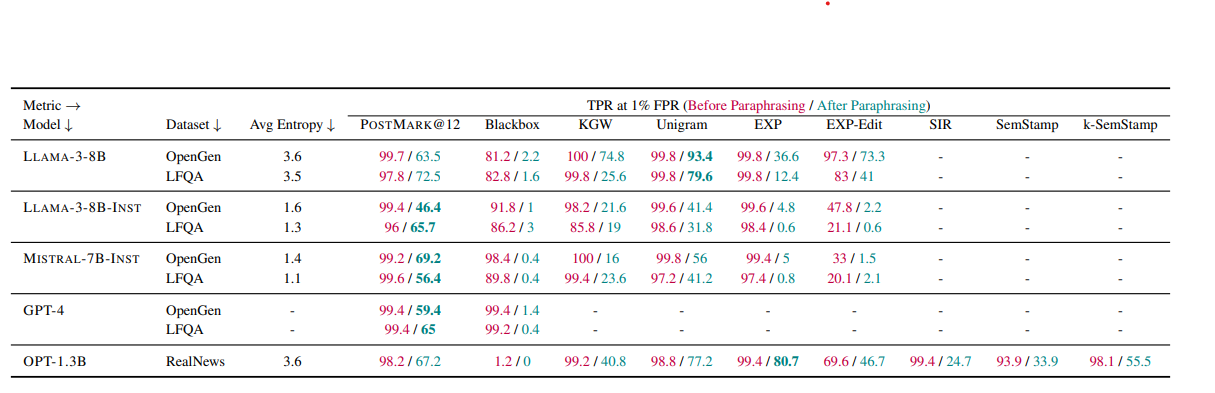}
    \caption{Comparison between PostMark and lexical watermarking approaches, reproduced from \cite{chang2024postmarkrobustblackboxwatermark}.}
    \label{fig:postmark}
\end{figure*}

Table \ref{tab:tpr} compares the performance of our watermarking method with the published PostMark results \cite{chang2024postmarkrobustblackboxwatermark}. To ensure a fair comparison, we consider only the results obtained using GPT-4. Our method achieves a true positive rate (TPR) that is approximately one percentage point lower than PostMark; however, both methods remain close to 100\%, indicating that our RST-based approach is a competitive alternative to statistical watermarking techniques. As expected, our method is more robust to paraphrasing. Notably, from the results reported in the PostMark paper (reproduced here on Figure \ref{fig:postmark})  
it can be seen that both PostMark and our approach are much less sensitive to paraphrasing than all statistical watermarking baselines, with the exception of the Unigram model.

\subsection{Ablation Tests}

\begin{table*} 
\centering
\caption{Ablation testing result over all 3 datasets using GPT-4.1}
\begin{tabular}{lcc}
\toprule
\textbf{Test} & TPR & FPR \\
\midrule
Relation Removal    & 96\% & \textbf{5.33\%} \\
No target   & 92\% & 4\% \\
No Penalties & 92\% & 0\% \\
No target and Penalties  & \textbf{86\%} & 0\% \\
\bottomrule
\end{tabular}
\label{tab:abl}
\end{table*}

\begin{figure*} 

\begin{minipage}{0.7\textwidth}
    \begin{subfigure}{\linewidth}
        \includegraphics[width=\linewidth]{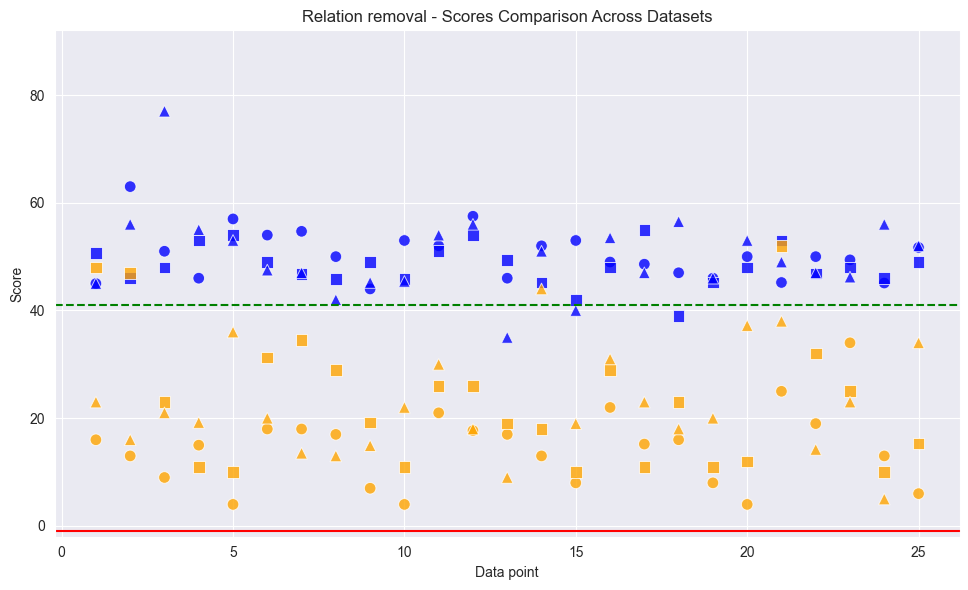}
        \caption{Relation Removal}
        \label{fig:relationremove}
    \end{subfigure}

    \vspace{6pt}

    \begin{subfigure}{\linewidth}
        \includegraphics[width=\linewidth]{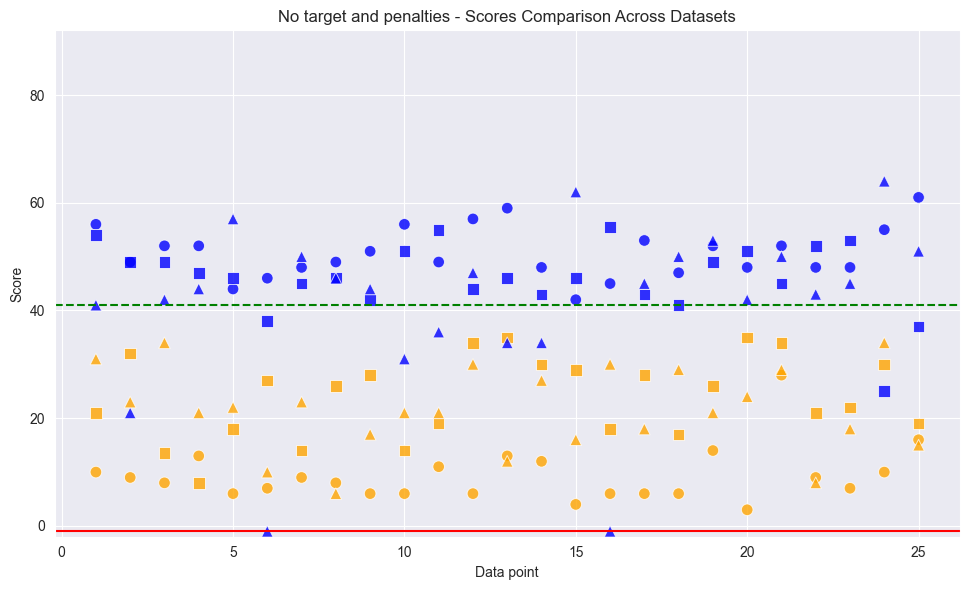}
        \caption{No target and Penalties }
    \end{subfigure}
\end{minipage}
\hfill
\begin{minipage}{0.25\textwidth}
    \centering
    \begin{subfigure}{\linewidth}
        \includegraphics[width=\linewidth]{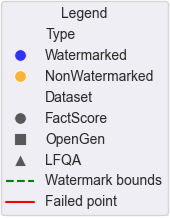}
        \caption{Legend}
        \label{fig:ablLeg}
    \end{subfigure}
\end{minipage}

\caption{Ablation results with shared legend.}
\label{fig:combined}
\label{fig:PandB} 
\end{figure*}

We conducted a series of ablation studies on our system using 25 prompts from each dataset, namely OpenGen, FactScore, and LFQA, for a total of 75 test samples. All experiments were performed on the same set of 75 samples using GPT-4.1. The results are reported in Table \ref{tab:abl}. Our findings show that removing the relation definitions has the largest negative effect on the false positive rate (FPR), increasing it from 1\% to 5.33\%. This may be due to a rise in hallucinations caused by the reduced contextual information available to the model. Despite this change, the system still performs well in detecting watermarked text, achieving a true positive rate (TPR) of 96\%. However, the increase in FPR suggests that, without the additional context, the model is more likely to overestimate the score (Figure \ref{fig:relationremove}). The largest reduction in TPR occurs when the penalties and the target score for the embedder are removed, lowering the TPR to 86\%. This corresponds to a drop of 12.6\% across all three test sets, as shown in Table \ref{tab:abl}.

\subsection{Impact of Watermark on Text Quality}

Using RST relations as watermarks means that the model is not constrained to insert specific characters or words to encode the watermark. Instead, the watermark operates at the level of text structure and discourse flow. This structure can, in principle, be customized for different use cases by assigning different scores and positional modifiers, although that setting is not explored here. As a result, the generated watermarked text remains similar to the original not only in meaning but also in length, as shown in Table \ref{fig:textcomp}.

Figure \ref{fig:Parcomp} presents two closely related texts: the first is watermarked, and the second is a paraphrased version of it. Both texts preserve the same overall meaning and broad discourse structure. Both are identified as having \textit{contrast} and \textit{interpretation} as their central relations, but in the paraphrased version, \textit{restatement} is placed as a \textit{satellite} over a \textit{nucleus}, which reduces its influence. The paraphrased text therefore preserves the same rhetorical intent, but it also flattens some explicit discourse markers and reduces relation density. A detection model tailored to rhetorical structure would likely identify this more effectively than a generic model such as GPT, especially if the scoring scheme and selected relations were further refined. 

\section{Conclusions, Limitations and Future Work}
\label{sec:conclusions_limitations_future}
\subsection{Conclusions}

This paper introduced a discourse-level, prompt-based watermarking approach that uses Rhetorical Structure Theory (RST) to embed attribution signals through rhetorical relations rather than token distributions. The core theoretical contribution is the observation that many meaning-preserving rewrites preserve discourse intent and organisation more reliably than surface form, and that these discourse relations can therefore act as a semantically grounded carrier for watermark information. Empirically, we show that this design can improve robustness to paraphrasing while maintaining output quality, and can do so without requiring access to model internals.

Our method is motivated by the detectability--robustness--quality trade-off that has limited prior watermarking. Token-level schemes can be highly detectable but are often brittle to paraphrase, whereas aggressive robustness can harm fluency or meaning. By shifting the carrier to discourse structure, we target robustness to paraphrasing without forcing unnatural lexical constraints. We also retain interpretability, as the watermark is expressed in terms of explicit rhetorical relations that can be inspected and audited.

\subsection{Limitations}
First, our evaluation relies primarily on GPT-4.1 for generation and scoring, and we do not provide cross-model validation. This limits claims about portability to smaller or differently trained LLMs (for example, open-weight models) and to systems with weaker instruction following. The approach is prompt-based and therefore in principle model-agnostic, but practical performance will depend on whether a given model can (i) follow relation-guidance prompts and (ii) express the intended discourse patterns with sufficient consistency.

Second, our adversarial testing is limited to single-pass paraphrasing. We do not evaluate stronger, adaptive attacks such as multi-round paraphrasing, summarisation followed by rephrasing, cross-lingual back-translation, or mixed transformations that explicitly target discourse structure. These attacks may reduce detectability further and could reveal failure modes that do not arise under generic paraphrase.

Third, scalability remains untested. Our experiments focus on relatively short texts (up to 250 words) and a small set of genres. It is unclear how relation density and the watermark objective scale with longer documents, and whether the same prompting strategy remains stable for genres that deviate from expository prose (for example, poetry, code, or highly technical writing). Longer texts also introduce more degrees of freedom for both the inserter and an attacker, which may affect detectability and robustness.

Fourth, while we use a weighted relation set in practice, we do not provide a full analysis explaining why particular relations are especially suitable watermark carriers, nor do we isolate how relation selection drives robustness. In particular, relations with clear discourse functions (for example, contrast or cause-like relations) may provide stronger constraints on discourse organisation than looser relations, but our current study does not systematically test this hypothesis.

Finally, we do not report quantitative RST diagnostics that directly measure whether the generated text realises the intended RST pattern. Because our pipeline is prompt-based, the model may produce text that appears coherent while only partially satisfying the designed relation plan, or it may implicitly ``hallucinate'' relations that are not supported by the text in a strict discourse-analytic sense. We therefore cannot fully characterise (i) relation density realised in the output, (ii) consistency of relation placement across generations, or (iii) accuracy of any automated relation labelling used within the pipeline.

\subsection{Future Work}
Several directions follow naturally from these limitations and are actionable. (1) Cross-model validation: evaluate the method across closed and open models (including smaller instruction-tuned LLMs) to understand how model capability affects embedding and detection, and to identify prompt designs that transfer. (2) Stronger adversarial evaluation: test multi-round paraphrasing, summarisation-plus-rewrite, and cross-lingual transformations, and include adaptive attackers that explicitly aim to alter discourse relations while preserving meaning. (3) Scalability studies: extend evaluation to longer documents and diverse genres, and investigate how to normalise watermark strength as length increases.

A particularly promising direction is to replace or augment prompt-only discourse control with a dedicated discourse component. This could include fine-tuning a discourse parser or relation classifier on RST-style corpora, then using it as an external constraint or reward model to guide generation toward desired relation profiles. Such a component would also enable quantitative RST analysis, for example reporting realised relation densities, parser confidence, and agreement between intended and inferred relations. Finally, cross-language validation using multilingual discourse resources could clarify whether discourse-level carriers remain stable under translation and whether multilingual attackers can reliably remove the watermark.

\bibliographystyle{IEEEtran} 
\bibliography{bibliography}

\section{Appendix}

The following prompts were used for each dataset.
Prompts and dataset were taken from \cite{chang2024postmarkrobustblackboxwatermark}:

\begin{itemize}
    \item \textbf{Opengen:}
    
    \texttt{prompt = "Generate a continuation for the following text in 200-250 words, only include the continuation in your response.\textbackslash n\textbackslash n\{ex['prefix']\}"}

    \item \textbf{LFQA (Large Format Question Answers):}

    \texttt{prompt = "Answer the following question in 200-250 words.\textbackslash n\textbackslash n\{ex['prefix']\}"}

    \item \textbf{Factscore:}

    \texttt{prompt = "Biography of \{ex['title']\}:"}

    \item \textbf{paraphrasing:}

    \texttt{prompt = "Given some previous context and a sentence following that context, paraphrase the current sentence. Only return the paraphrased sentence in your response.\newline Previous context: \{pText\} \newline Current sentence to paraphrase: \{sentence\}.\newline Your paraphrase of the current sentence:"}

\end{itemize} 

\end{document}